%% file: main.tex
\documentclass[letterpaper]{article}
\usepackage[preprint]{aaai2027}
\copyrighttext{Preprint.}
\usepackage[hyphens]{url}
\usepackage{graphicx}
\usepackage{natbib}
\usepackage{caption}
\usepackage{multirow}
\usepackage{amsmath}
\usepackage{amsfonts}
\usepackage{amssymb}
\usepackage{xcolor,colortbl}
\usepackage{booktabs}

\title{S2LMem: Brain-Inspired Short- and Long-Term Memory for\\ Continual Learning over Long Task Sequences}
\author{
    Yunxiang Fu, Meng Lou, Yizhou Yu\corresponding
}
\affiliations{
    School of Computing and Data Science, The University of Hong Kong\\
    yunxiang@connect.hku.hk, loumeng@connect.hku.hk, yizhouy@acm.org
}

\begin{document}

\maketitle

\begin{abstract}
Class-incremental continual learning over hundreds of tasks requires not only resistance to catastrophic forgetting, but also sufficient plasticity to learn new classes and efficient inference as the task sequence grows.
Brain-inspired short- and long-term content-addressable memory offers multiple advantages in the context of continual learning.
Knowledge learned from multiple tasks can co-exist in the same memory without severe interference. Separating rapid learning in short-term memory from long-term retention also provides a new perspective on controlling interference. In addition, the cost of memory retrieval during inference is independent of the number of learned tasks.
In this paper, we therefore propose \textbf{S2LMem}, a pair of short-term and long-term content-addressable memory banks integrated into a pretrained vision transformer to facilitate continual learning.
S2LMem is shared across tasks and transformer layers.
Training for each task first updates the keys and values in the short-term memory through gradient backpropagation, then infuses the updated short-term memory into the long-term memory.
However, such infusion could destroy historical knowledge stored in the long-term memory.
We thus introduce \textbf{stable long-term consolidation} (SLC), which maintains and updates a protected set of frequently retrieved keys. Instead of overwriting the long-term memory, for keys in the protected set and values they address, corresponding entries in the short-term and long-term memory banks are effectively consolidated.
On OmniBenchmark-1K after 301 tasks, S2LMem achieves 67.13\% final accuracy versus 68.51\% for CARE, with 94.4\% fewer extra parameters and $19\times$ the throughput.
Across four benchmarks spanning 50 to 301 tasks, hybrid configurations combining S2LMem and task-specific adapters reduce extra parameters and increase throughput for both CARE and MiN.
Final accuracy stays within 0.12 percentage points of CARE and improves on MiN by 2.19 to 4.92 points.
\end{abstract}

\begin{links}
    \link{Code}{https://github.com/yunxiangfu2001/S2LMem}
\end{links}

\section{Introduction}
In real-world applications, training data may arrive sequentially as environments evolve~\cite{lesort2020continualrobot,de2021surveyCIL}.
A model must therefore continuously learn new knowledge without forgetting existing knowledge.
Standard deep neural networks do not satisfy this requirement as optimizing them on new data can destroy existing knowledge, causing catastrophic forgetting~\cite{li2017lwf,kirkpatrick2017EWC,rusu2016progressiveNN}.
Continual learning (CL) studies how models can learn from such evolving data streams while retaining historical knowledge.
Class-incremental learning (CIL) is particularly challenging because classes arrive sequentially in tasks, and during inference, the model must discriminate among all classes seen so far without knowing the task identity~\cite{masana2022CILsurvey}.
As CIL extends from short task sequences to streams containing a much larger number (e.g. hundreds) of tasks, preventing forgetting is no longer sufficient.
The model must also retain learning plasticity, which is the ability to learn new tasks, while remaining efficient as the number of tasks grows.

With the rise of pretrained models (PTMs), parameter-efficient fine-tuning (PEFT) has become a popular approach to CIL.
Recent state-of-the-art methods for long task sequences allocate task-specific adapters or experts for each task to provide sufficient plasticity, and freeze them after training each task to protect historical knowledge \cite{sun2025mos,wang2025tuna,jiang2509MIN,lou2026CARE}.
These adapter-expansion methods achieve promising results on long task sequences~\cite{lou2026CARE}.
However, these PEFT modules are inserted at multiple transformer layers for every task so their parameter count and inference latency grow with the number of tasks.
This means even lightweight modules accumulate substantial cost over streams of hundreds of tasks, which becomes a central bottleneck.

\begin{figure*}[t]
    \centering
    \includegraphics[width=0.99\textwidth]{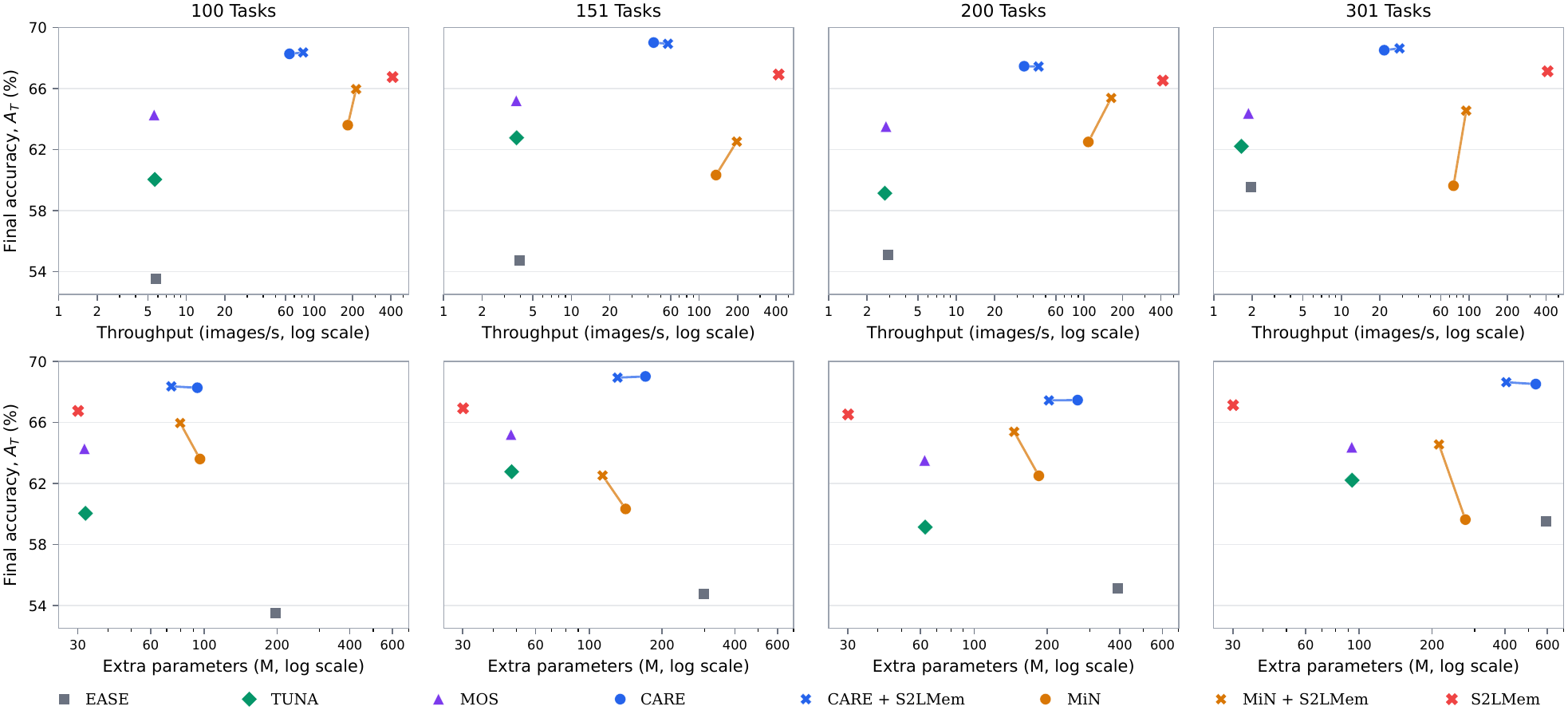}
    \caption{Comparison of final accuracy, extra parameters, and throughput for representative adapter‑expansion methods on OmniBenchmark‑1K (100–301 tasks).
    Extra parameters = total parameters $-$ frozen backbone.
    Inference speed is measured on an L40S GPU using the final checkpoint after training all tasks with a batch size of 32. X-axis is log scale.}
\label{fig:intro_comparison}
\end{figure*}

On the other hand, a learning system with short- and long-term content-addressable memory offers multiple advantages in the context of continual learning.
First, it is well suited for the continual learning scenario through a two-stage process in which a new task is first learned rapidly as short-term memory without interfering with long-term memory, and the short-term memory is subsequently consolidated with long-term memory in a way that preserves historical knowledge. Thus, separating rapid learning in short-term memory from long-term retention provides a new perspective on controlling interference~\cite{kumaran2016cls,lindsey2024selective}.
Second, when a content-addressable memory is integrated into a pretrained model to facilitate continual learning, only a sparse subset of values stored in the memory is retrieved and involved in a network forward pass. As a result, knowledge learned from multiple tasks can co-exist in the same memory without severe interference, which mitigates the stability-plasticity tension. Third, the cost of memory retrieval during inference is independent of the number of learned tasks.

Given the above observations, we introduce \textbf{S2LMem}, a pair of short-term and long-term content-addressable memory (key-value memory) banks integrated into a pretrained vision transformer for class-incremental continual learning.
S2LMem adopts the aforementioned short-to-long-term memory organization, and is shared across tasks and transformer layers.
For each input token, a small set of values is retrieved from one of the memory banks in S2LMem and aggregated into a residual, which is used to enhance the task-specific knowledge of the pretrained backbone.
S2LMem plays the same role as an adapter inside a transformer layer, and can replace all task-specific adapters in all or a subset of transformer layers.
In the latter case, the remaining layers retain the original adapters, allowing the model to combine shared memory with task-specific modules.

S2LMem maintains and updates a protected set of frequently retrieved keys across all learned tasks. The role of retrieval in strengthening retention of biological memory motivates using retrieval frequency to identify knowledge that should be consolidated~\cite{karpicke2008retrieval}.
When task $t$ is learned, the keys and values of the short-term memory are updated through gradient backpropagation.
After learning each task, \textbf{stable long-term consolidation} (SLC) incorporates the most frequently used keys into the protected set. During the consolidation of short-term memory with long-term memory, for keys in the protected set and values they address, the corresponding entries in the short-term and long-term memory banks are merged using a moving average. For the remaining keys and values, the long-term memory is simply overwritten with the short-term memory.
This paired short- and long-term memory system supports knowledge reuse across tasks.

We extensively evaluate the effectiveness of S2LMem for long task sequences ranging from 50 to 301 tasks, using commonly-used benchmarks including ImageNet-R \cite{hendrycks2021ImagenetR}, ImageNet-A \cite{hendrycks2021ImagenetA}, and ObjectNet \cite{barbu2019objectnet}, as well as OmniBenchmark-1K \cite{lou2026CARE}, which was designed for long task sequence CIL.
Figure~\ref{fig:intro_comparison} summarizes the trade‑off for 100–301 tasks on OmniBenchmark‑1K.
A pure fixed-size S2LMem configuration (no task-specific adapters) achieves a competitive 67.13\% final accuracy on 301 tasks while reaching 411.9 images/s, which is \textbf{19$\times$ faster} than CARE~\cite{lou2026CARE}.
Additionally, S2LMem can be integrated into state-of-the-art adapter-expansion methods, such as CARE \cite{lou2026CARE} and MiN \cite{jiang2509MIN}, to significantly reduce the parameter count and increase throughput while maintaining or improving the final accuracy.
For example, on 301 tasks, CARE+S2LMem (68.63\% final accuracy $A_T$) retains the performance of CARE (68.51\%) while using $24.4\%$ fewer parameters and achieving $31\%$ higher throughput.
MiN+S2LMem delivers even larger gains, where $A_T$ improves by an absolute $+4.92$\% and throughput increases by $26\%$.
These results demonstrate that S2LMem achieves an excellent balance between performance and efficiency in long‑sequence CIL.

\noindent Our main contributions are as follows:
\begin{itemize}
    \item We introduce \textbf{S2LMem}, a learnable memory module that can be used alone or integrated into adapter‑expansion methods for efficient long‑sequence class‑incremental learning.

    \item We propose \textbf{SLC}, which uses retrieval frequency to select key components and limits subsequent changes to both these components and the values they address, without freezing either.

    \item Experiments demonstrate that S2LMem can substantially improve throughput while maintaining competitive performance for CIL up to 301 tasks.
\end{itemize}

\begin{figure*}[t]
    \centering
    \includegraphics[width=0.99\textwidth]{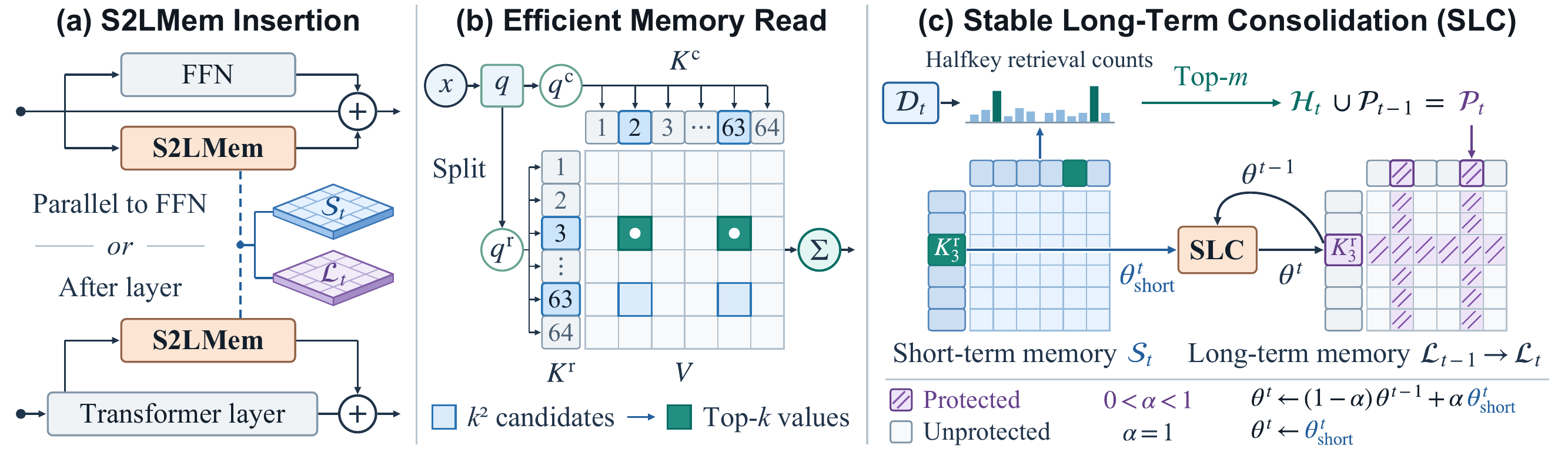}
     \caption{Overview of S2LMem.
\textbf{(a)} A shared pair of fixed-size, content-addressable memory banks replaces task-specific adapters.
\textbf{(b)} Each token retrieves the top-$k$ values from short-term memory during training and long-term memory at inference. The bank projects and scales their weighted sum to form the residual.
\textbf{(c)} After each task, SLC adds the $m$ most frequently retrieved halfkeys to the protected long-term memory. The protected set retains a fraction of the short-term update for protected halfkeys and the values in their rows or columns (purple), and the full update for all other entries.}
\label{fig:method}
\end{figure*}

\section{Related Work}
\label{sec_related}

\textbf{Pretrained-Model-Based Continual Learning.}
Early methods combat forgetting via regularization~\cite{kirkpatrick2017EWC,zenke2017SI}, distillation~\cite{li2017lwf}, replay~\cite{rebuffi2017icarl,lopez2017gradientGEM}, isolation~\cite{aljundi2017expertGate,mallya2018packnet}, and expansion~\cite{rusu2016progressiveNN}.
With the advance of representation learning in pretrained models~\cite{dosovitskiy2020vit,radford2021CLIP,fu2025segman,lou2025sparx,lou2025transxnet,lou2025overlock,shi2026vitRegister,lou2026a2mamba,lou2026overcoming}, parameter-efficient adaptation has become the leading paradigm.
Prompt-based methods~\cite{wang2022L2P,wang2022dualprompt,smith2023coda} and low-rank approaches~\cite{liang2024inflora,Wu2025SDLoRA} reuse a compact set of learnable parameters across tasks, avoiding per-task growth but forcing a fixed capacity to serve an increasingly long sequence.
Adapter-expansion methods, including EASE~\cite{zhou2024EASE}, SEMA~\cite{wang2025sema}, MOS~\cite{sun2025mos}, TUNA~\cite{wang2025tuna}, MiN~\cite{jiang2509MIN}, and CARE~\cite{lou2026CARE}, instead add task-specific modules to protect historical task knowledge while providing new capacity for later tasks.
This supports strong long-sequence performance, but parameters and inference cost grow with the number of tasks.
S2LMem directly addresses the scalability limitation of adapter expansion.
Unlike compact prompt or low-rank subspace methods, which lose accuracy on long sequences, S2LMem maintains competitive performance through a large fixed-size trainable memory paired with a novel long-term memory consolidation mechanism SLC.

\textbf{Memory in Continual Learning.}
Continual learners access stored knowledge in different ways.
Replay methods revisit selected samples, prototype methods match compact class summaries/statistics, prompt methods retrieve learned prompts, and expansion methods select or aggregate task-specific modules~\cite{rebuffi2017icarl,zhou2025APER,wang2022L2P,jiang2509MIN,lou2026CARE}.
In S2LMem, all tasks and selected transformer layers share the same pair of fixed-size memory banks.
Each token forms its own query and retrieves a small set of values through product-key addressing~\cite{lample2019pkm}.
Because the memory size and the number of retrieved values per token are fixed, the cost per retrieval is independent of the number of learned tasks. Thus, content-addressable memory is efficient for long task sequences.

However, early works focus on short task sequences with only 10 to 20 tasks. For example, L2P~\cite{wang2022L2P} retrieves knowledge by content-based retrieval. However, adapting its pool to new classes can interfere with knowledge learned in old tasks.
To reduce interference, DualPrompt~\cite{wang2022dualprompt} assigns each task an expert prompt, while CODA-Prompt~\cite{smith2023coda} freezes earlier prompt components and learns new ones.
These works suffer from limited learning capacity, leading to poor performance compared to adapter-expansion methods.
In contrast, our S2LMem makes the entire short-term memory trainable, providing sufficient capacity to learn new tasks and consolidate the acquired knowledge with long-term memory.

In biological memory, separating rapid learning in short-term memory from long-term retention offers an effective way to control interference~\cite{kumaran2016cls,lindsey2024selective}.
A related work Co$^2$In~\cite{sun2026co2in} follows this principle by using a neural network as working memory and projecting its learned task-specific weights onto a shared basis for long-term storage. Therefore, independent projection coefficients are stored for each task. As each input must be processed using all task-specific coefficients before final aggregation, its inference cost increases with the number of learned tasks.
Additionally, their residual encoding was developed for training from scratch and does not transfer to pretrained ViTs.
In contrast, the inference cost of our proposed S2LMem does not depend on the number of learned tasks and can be integrated into existing pretrained models.
To our knowledge, S2LMem is the first content-addressable memory to achieve continual learning performance competitive with adapter-expansion methods over long task sequences.

\section{Method}
\label{sec_method}

\subsection{Problem Setup}
\label{sec_setup}

We study exemplar-free class-incremental learning (CIL) over a data stream $\mathcal{D}=\{\mathcal{D}_t\}_{t=1}^{T}$ of $T$ sequential tasks. Task $t$ provides $\mathcal{D}_t=\{(x_i^t,y_i^t)\}_{i=1}^{n_t}$, where $x_i^t$ is an image, $y_i^t$ belongs to the task label set $\mathcal{Y}_t$, and $n_t$ denotes the number of samples for task $t$.
The label sets are disjoint, so $\mathcal{Y}_s\cap\mathcal{Y}_t=\emptyset$ for every $s\ne t$.
When task $t$ arrives, data from historical tasks ($\mathcal{D}_1$ to
$\mathcal{D}_{t-1}$) are unavailable.
After task $T$, the learner needs to classify all classes seen during training.

For adapter-based expansion methods, the learner consists of a frozen pretrained backbone $\mathcal{F}$, a growing set of task-specific adapters attached to each layer, and an expanding classifier $\mathbf{W}_t\in\mathbb{R}^{d\times|\bigcup_{s=1}^t\mathcal{Y}_s|}$.
At task $t$, the classifier is extended with new weight vectors for $\mathcal{Y}_t$, and is trained together with a new adapter.
Both are frozen after training.
During inference, the model routes the input to an adapter or aggregates outputs from multiple adapters to obtain the final class prediction.

Let $\Omega$ denote the layers where S2LMem replaces these adapters.
A memory read supplies a residual in the original adapter position, parallel to the feed-forward network in CARE or after the transformer block in MiN (Fig.~\ref{fig:method}a).
In the hybrid configuration, layers outside $\Omega$ still use task-specific adapters and their inference procedure.
When $\Omega$ covers all adaptation layers, no task-specific adapters remain.

\subsection{Short- and Long-Term Memory}
\label{sec_halfkey_memory}

Learning a new class may require updating the same memory entries that the model relies on to recognize earlier classes.
To address this, our memory design is inspired by biological short- and long-term memory.
Specifically, according to complementary learning systems theory, the hippocampus rapidly encodes individual experiences, while the neocortex gradually integrates knowledge across experiences~\cite{kumaran2016cls}.
Knowledge consolidation is selective~\cite{lindsey2024selective}, and repeated retrieval can strengthen long-term retention~\cite{karpicke2008retrieval}.

According to these principles, S2LMem consists of a pair of fixed-size key-value memory banks shared across tasks and all layers in $\Omega$.
A short-term bank adapts to the current task, while the long-term bank carries knowledge from one task to the next.
Both banks have the same structure, so every short-term key and value has a long-term counterpart at the same address. We next describe the architecture of these memory banks.

\paragraph{Sparse memory read.}
As shown in Fig.~\ref{fig:method} (b), we implement a memory bank as an input‑conditioned key‑value lookup table with $N$ learnable value vectors.
For each input token, a small set of values is retrieved from the memory bank and aggregated into a residual.
To efficiently read from the memory bank, S2LMem uses product‑key addressing to retrieve values.

Let $N=n^2$ and $\mathbf{x}\in\mathbb{R}^{d}$ be an input token feature.
Instead of $N$ dense keys, the bank stores row and column halfkey tables $\mathbf{K}^{\mathrm{r}},\mathbf{K}^{\mathrm{c}}\in\mathbb{R}^{n\times d_k/2}$, with $d_k$ as the query/key dimension.
A query projection $W_q\in\mathbb{R}^{d_k\times d}$ maps $x$ to a query whose two halves score these tables independently. Every row‑column pair $(i,j)$ defines one address in the value table $\mathbf{V}\in\mathbb{R}^{n\times n\times d_v}$, giving $N$ values with $d_v$ channels. The bank also contains an output projection $W_v\in\mathbb{R}^{d\times d_v}$ and a learnable scalar $\gamma$ initialized to zero.

Precisely, the \textbf{memory read} operation is defined as follows.
For a token $x$, we first compute and split the query
\begin{equation}
\mathbf{q}=W_q\mathbf{x},\qquad
(\mathbf{q}^{\mathrm{r}},\mathbf{q}^{\mathrm{c}})=\operatorname{Split}(\mathbf{q}),
\label{eq_query}
\end{equation}
where $\mathbf{q}\in\mathbb{R}^{d_k}$ and $\operatorname{Split}$ divides it along the channel dimension into $\mathbf{q}^{\mathrm{r}},\mathbf{q}^{\mathrm{c}}\in\mathbb{R}^{d_k/2}$. The score of an address $(i,j)$ is the sum of two independent inner products
\begin{equation}
s_{ij}(\mathbf{x})=
\langle\mathbf{q}^{\mathrm{r}},\mathbf{K}^{\mathrm{r}}_i\rangle+
\langle\mathbf{q}^{\mathrm{c}},\mathbf{K}^{\mathrm{c}}_j\rangle.
\label{eq_halfkey_score}
\end{equation}
We retain the $k$ highest‑scoring row halfkeys and the $k$ highest‑scoring column halfkeys. Their Cartesian product produces $k^2$ candidate addresses. Among these candidates, the $k$ largest combined scores define the retrieved set $\mathcal{I}_k(\mathbf{x})$. The normalized weight for an address in $\mathcal{I}_k(\mathbf{x})$ and the memory read are
\begin{align}
a_{ij}(\mathbf{x})&=
\frac{\exp(s_{ij}(\mathbf{x}))}
{\sum_{(r,c)\in\mathcal{I}_k(\mathbf{x})}\exp(s_{rc}(\mathbf{x}))},
\label{eq_read_weight}\\
\mathcal{M}_{\Phi}(\mathbf{x})&=
\gamma\left(W_v\sum_{(i,j)\in\mathcal{I}_k(\mathbf{x})}a_{ij}(\mathbf{x})\mathbf{V}_{ij}\right).
\label{eq_memory_read}
\end{align}

A dense key table stores one $d_k$-dimensional key for each of the $N$ values, requiring $Nd_k$ parameters and $Nd_k$ multiplications for key scoring (computing all $s_{i,j}$).
The two halfkey tables require $2n(d_k/2)=nd_k$ parameters and multiplications.
Since $N=n^2$, factorization reduces key storage and key scoring by a factor of $n=\sqrt{N}$ while retaining all $N$ value vectors.

\textbf{Continual training}.
The short-term memory in S2LMem is responsible for learning individual tasks, and the long-term memory is not directly involved except for short-term memory initialization.
When learning task $t$, every key and value in short-term memory $\mathcal{S}_t$ are trainable with gradient backpropagation.
We initialize $\mathcal{S}_t$ with long-term memory $\mathcal{L}_{t-1}$. For the first task, $\mathcal{L}_0$ contains randomly initialized keys and values.
Both memory banks and all layers in $\Omega$ share $W_q$, $W_v$, and $\gamma$.
We train them on the first task and then freeze them to keep the query and output spaces fixed.

After learning each individual task, \textbf{stable long-term consolidation} (SLC) merges $\mathcal{S}_t$ with $\mathcal{L}_{t-1}$ to produce $\mathcal{L}_t$.
We use long-term memory $\mathcal{L}_t$ for inference and for initializing short-term memory for the next task.

\textbf{Remark.}
The factorized lookup in S2LMem follows Product Key Memory (PKM), originally proposed for large language models~\cite{lample2019pkm}.
PKM provides efficient memory read, but does not by itself specify how to retain knowledge when the memory is updated across a sequence of tasks. Importantly, training on a new task can overwrite information used by earlier tasks.
We extend the factorized lookup to a continual learning setting over long task sequences by using a pair of short- and long-term memory banks.

\begin{table*}[t]
  \centering
  \caption{Comparison on OmniBenchmark-1K with 100 to 301 tasks. Bold and underlined values indicate the best and second-best accuracy, respectively. S2LMem in the last row replaces all task-specific adapters and uses MiN's classifier, achieving strong final accuracy with high throughput.}
  \label{tab:main_long}
  {\small
  \setlength{\tabcolsep}{1mm}
  \begin{tabular}{l|cccc|cc|cc|cccc}
    \toprule
    \multirow{3}{*}{Method}
      & \multicolumn{4}{c|}{100 Tasks (B10 Inc10)}
      & \multicolumn{2}{c|}{151 Tasks}
      & \multicolumn{2}{c|}{200 Tasks}
      & \multicolumn{4}{c}{301 Tasks (B100 Inc3)} \\
      & & & Extra &
      & \multicolumn{2}{c|}{(B100 Inc6)}
      & \multicolumn{2}{c|}{(B5 Inc5)}
      & & & Extra & \\
      & $\bar{A}$ & $A_T$ & Params. (M) & Images/s
      & $\bar{A}$ & $A_T$
      & $\bar{A}$ & $A_T$
      & $\bar{A}$ & $A_T$ & Params. (M) & Images/s \\
    \midrule
    L2P          & 60.91 & 48.87 & 0.82  & 319.3  & 24.94 & 10.49 & 57.53 & 45.25 & 23.07 & 9.03  & 0.82  & 318.1 \\
    DualPrompt   & 62.18 & 49.45 & 10.08 & 308.5  & 27.57 & 12.90 & 59.13 & 45.62 & 23.41 & 9.30  & 28.76 & 307.28 \\
    CODA-Prompt  & 64.16 & 51.75 & 4.61  & 304.56 & 45.43 & 34.01 & 60.22 & 47.56 & 34.77 & 22.11 & 12.33 & 302.82 \\
    APER-Adapter & 73.23 & 62.24 & 2.73  & 311.25 & 72.10 & 62.99 & 72.49 & 61.53 & 72.08 & 62.99 & 2.73  & 311.25 \\
    EASE         & 65.00 & 53.54 & 196.5 & 5.7    & 63.78 & 54.76 & 67.23 & 55.13 & 68.15 & 59.54 & 590.0 & 1.96 \\
    SEMA         & 56.55 & 33.96 & 11.73 & 289.34 & 53.44 & 34.00 & 45.06 & 19.95 & 50.16 & 33.01 & 16.24 & 265.29 \\
    TUNA         & 71.93 & 60.04 & 32.3  & 5.7    & 70.80 & 62.77 & 71.45 & 59.14 & 70.17 & 62.21 & 93.4  & 1.65 \\
    MOS          & 76.80 & 64.27 & 32.0  & 5.6    & 76.01 & 65.20 & 75.92 & 63.51 & 74.91 & 64.37 & 93.1  & 1.88 \\
    \midrule
    CARE
      & \textbf{78.54} & \underline{68.27} & 93.6 & 64.2
      & \underline{77.65} & \textbf{69.01}
      & \underline{78.00} & \underline{67.46}
      & \underline{77.18} & \underline{68.51} & 536.8 & 21.7 \\
    \rowcolor[rgb]{0.85,0.85,0.85}\textbf{CARE + S2LMem}
      & \underline{78.49} & \textbf{68.36} & 73.1 & 82.15
      & \textbf{77.73} & \underline{68.96}
      & \textbf{78.31} & \textbf{67.49}
      & \textbf{77.37} & \textbf{68.63} & 405.6 & 28.5 \\
    \rowcolor[rgb]{0.93,0.96,1.0}\textit{$\Delta$ vs. CARE}
      & {\footnotesize $-0.05$} & {\footnotesize $+0.09$} & {\footnotesize $\downarrow 21.9\%$} & {\footnotesize $\uparrow 28\%$}
      & {\footnotesize $+0.08$} & {\footnotesize $-0.05$}
      & {\footnotesize $+0.31$} & {\footnotesize $+0.03$}
      & {\footnotesize $+0.19$} & {\footnotesize $+0.12$} & {\footnotesize $\downarrow 24.4\%$} & {\footnotesize $\uparrow 31\%$} \\
    \midrule
    MiN
      & 75.46 & 63.60 & 96.0 & 183.6
      & 71.74 & 60.33
      & 74.94 & 62.50
      & 71.37 & 59.63 & 274.8 & 75.5 \\
    \rowcolor[rgb]{0.85,0.85,0.85}\textbf{MiN + S2LMem}
      & 77.53 & 65.96 & 79.5 & 213.4
      & 73.42 & 62.52
      & 76.72 & 65.38
      & 75.23 & 64.55 & 213.6 & 94.9 \\
    \rowcolor[rgb]{0.93,0.96,1.0}\textit{$\Delta$ vs. MiN}
      & {\footnotesize $+2.07$} & {\footnotesize $+2.36$} & {\footnotesize $\downarrow 17.2\%$} & {\footnotesize $\uparrow 16\%$}
      & {\footnotesize $+1.68$} & {\footnotesize $+2.19$}
      & {\footnotesize $+1.78$} & {\footnotesize $+2.88$}
      & {\footnotesize $+3.86$} & {\footnotesize $+4.92$} & {\footnotesize $\downarrow 22.3\%$} & {\footnotesize $\uparrow 26\%$} \\
    \midrule
    \rowcolor[rgb]{0.85,0.85,0.85}\textbf{S2LMem}
      & 77.91 & 66.75 & \textbf{30.1} & \textbf{411.90}
      & 76.54 & 66.92
      & 77.81 & 66.52
      & 76.04 & 67.13 & \textbf{30.1} & \textbf{411.90} \\
    \bottomrule
  \end{tabular}%
  }
\end{table*}

\subsection{Stable Long-Term Consolidation}
\label{sec_mem_write}

The short-term memory state $\mathcal{S}_t$ after learning task $t$ contains both newly acquired and previously consolidated knowledge.
Stable long-term consolidation (SLC) determines how much of each halfkey and value update in $\mathcal{S}_t$ should be transferred to long-term memory $\mathcal{L}_t$ (Fig.~\ref{fig:method}(c)).
Freezing every previously used entry prevents further adaptation and quickly reduces plasticity, whereas unrestricted updates preserve plasticity but allow earlier knowledge to be forgotten.
SLC takes an intermediate approach, retaining a different fraction of the update to each entry in the long-term memory according to its retrieval frequency and its role in product-key addressing.
It first protects frequently retrieved halfkeys, and then includes the values in their rows or columns.
These protected entries remain trainable on later tasks, but their updates are attenuated. All other halfkeys and values retain their full update.

\paragraph{Selecting halfkeys and associated values.}
After learning task $t$, we perform an additional forward pass over the current task data $\mathcal{D}_t$ using $\mathcal{S}_t$.
For every sample, token, and S2LMem layer in $\Omega$, we record the final top-$k$ addresses retrieved by the memory read.
Each retrieved address $(i,j)$ increments the count of row halfkey $\mathbf{K}^{\mathrm{r}}_i$ and column halfkey $\mathbf{K}^{\mathrm{c}}_j$ by one.
The resulting counts measure how frequently the current task uses each halfkey, providing an importance signal from the model's own retrieval behavior without storing past samples or consulting an external corpus.

Let $\mathcal{H}_t$ contain the $m$ most frequently retrieved halfkeys for task $t$, ranked jointly over the $2n$ row and column halfkeys, where $m$ is a hyperparameter set to 2.
We accumulate selected halfkeys in a protected set:
\begin{equation}
    \mathcal{P}_t=\mathcal{P}_{t-1}\cup\mathcal{H}_t,
\label{eq_protected_set_hamwrite}
\end{equation}
with $\mathcal{P}_0=\emptyset$. Since $\mathcal{H}_t$ may overlap with $\mathcal{P}_{t-1}$, each task adds at most $m$ new halfkeys.

Under product-key addressing, each halfkey contributes to the scores of all $n$ addresses in its row or column.
Stabilizing the halfkey alone would still allow later tasks to overwrite the associated values.
We therefore protect each selected halfkey and every value whose row or column contains a halfkey in $\mathcal{P}_t$.

Let $\Phi_{\mathrm{kv}}$ denote the halfkey and value parameters of a memory bank.
The selected halfkeys and associated values form its long-term subset $\Phi_{\mathrm{long}}^t\subseteq\Phi_{\mathrm{kv}}$ after task $t$. The remaining parameters, $\Phi_{\mathrm{free}}^t=\Phi_{\mathrm{kv}}\setminus\Phi_{\mathrm{long}}^t$, remain fully plastic.

\paragraph{Retaining a fraction of each update.}
Before learning task $t$, we copy the halfkeys and values from $\mathcal{L}_{t-1}$ to $\mathcal{S}_t$.
Training then updates the full short-term memory bank via backpropagation, while $\mathcal{L}_{t-1}$ keeps the pre-task state of each entry. For an individual parameter, let $\theta_{\mathrm{short}}^t$ denote its value in $\mathcal{S}_t$ after training, and $\theta^{t-1}$ denote its value in $\mathcal{L}_{t-1}$. For each halfkey or value in $\Phi_{\mathrm{long}}^t$, SLC updates the long-term memory and fills in $\mathcal{L}_{t}$ by interpolating between these two states:
\begin{equation}
    \theta^t \leftarrow (1-\alpha)\,\theta^{t-1}
       + \alpha\,\theta_{\mathrm{short}}^t,
\label{eq_memory_write}
\end{equation}
where $\alpha$ specifies the fraction of the current update that the entry retains.

This coefficient depends on whether the halfkey or value was already associated with long-term memory before task $t$.
A halfkey in $\mathcal{P}_{t-1}$ retains $\alpha_{\mathrm{old}}=0.25$ of its update, while a value associated with one of these previously selected halfkeys retains $\alpha_{\mathrm{value}}=0.50$.
A halfkey selected for the first time, or a value newly associated with one, retains $\alpha_{\mathrm{new}}=0.90$.
If a value lies at the intersection of a previously selected row and a newly selected column, it is already associated with long-term memory and receives $\alpha_{\mathrm{value}}$.
All other halfkeys and values maintain their full post-training state, equivalent to $\alpha=1$.

This rule also covers the first task. Because $\mathcal{P}_0=\emptyset$, all halfkeys and values selected after the first task are new and retain $\alpha_{\mathrm{new}}=0.90$ of their change from initialization. For every subsequent task, training starts from a copy of the consolidated memory bank, so prior long-term knowledge is available to be retrieved and adapted.

\paragraph{Scaling with the number of tasks.}
When S2LMem replaces task-specific adapters in the $|\Omega|$ layers, it avoids allocating an adapter in each of those layers for every task.
This removes up to $T|\Omega|$ adapter instances after $T$ tasks.
The parameter count and the cost per memory read of the shared memory banks in S2LMem do not depend on $T$, and their fixed storage cost is amortized over the task sequence.

In both configurations, the classifier grows as new classes arrive. In a hybrid configuration, adapters in layers outside $\Omega$ also grow with the task count. The choice of $|\Omega|$ therefore trades dedicated network capacity against memory efficiency. Replacing more layers removes more adapter instances, while retaining more adapters preserves more dedicated network capacity.
Tables~\ref{tab:main_long} and~\ref{tab:abl_layers} quantify this tradeoff with 301-task results and an accuracy-throughput sweep over $|\Omega|$.

\section{Experiments}

\subsection{Experimental Setting}
\label{sec_exp_setup}

\textbf{Datasets.}
We evaluate CIL on standard benchmarks, including ImageNet-R~\cite{hendrycks2021ImagenetR},
ImageNet-A~\cite{hendrycks2021ImagenetA}, and
ObjectNet~\cite{barbu2019objectnet}, each with 200 classes divided into 50 tasks.
We further use OmniBenchmark-1K~\cite{lou2026CARE} and partition the dataset into 100, 151, 200, and 301 tasks to evaluate the scalability of S2LMem.
B-$b$ Inc-$e$ denotes $b$ classes in the first task and $e$ new classes per subsequent task.

\paragraph{Baselines.}
We integrate S2LMem into two state-of-the-art methods for long task sequence CIL: CARE \cite{lou2026CARE} which places task-specific modules in parallel to the FFN of the transformer block, and MiN \cite{jiang2509MIN} which places it after the block.
We retain the original training and inference protocol for both methods, which isolates the effect of S2LMem and assesses whether S2LMem generalizes across different adapter architectures.
As additional baselines, we compare with representative prompt-based methods (L2P~\cite{wang2022L2P}, Dual-Prompt \cite{wang2022dualprompt}, CODA-Prompt~\cite{smith2023coda}), and adapter-based methods
(EASE~\cite{zhou2024EASE}, APER-Adapter \cite{zhou2025APER}, SEMA \cite{wang2025sema}, MOS \cite{sun2025mos}, TUNA~\cite{wang2025tuna}).

\paragraph{Implementation details.}
Our main experiments use an ImageNet-21K pretrained ViT-B/16.
Default hybrid S2LMem configurations replace adapters at 3 layers uniformly distributed across layers ($\{3,7,11\}$) with one shared memory containing 64 row halfkeys, 64 column halfkeys, and 4096 values.
We use token-level top-16 retrieval with $d_k$ set to 768 and $d_v$ to 384.
The query and output projections are trained on the first task and then frozen.
SLC selects top-2 halfkeys after each task for consolidation.
All our experiments can be run using two L40S GPUs.
More training details are in the supplementary and Github.

\paragraph{Evaluation protocol and metrics.}
Let $A_t$ denote accuracy over all classes seen after task $t$.
We report average incremental accuracy $\bar{A}=\frac{1}{T}\sum_{t=1}^{T}A_t$ to summarize performance across the entire sequence, and final accuracy $A_T$ to measure the model’s ability to retain all knowledge after the last task.
The efficiency metrics are extra parameters (total parameters after $T$ tasks minus the frozen backbone) and throughput (images/s on a single L40S GPU, batch size 32, after all $T$ tasks).
Unlike CARE, which averages latency across intermediate task checkpoints, our throughput measures the full inference cost after training $T$ tasks.
Results are obtained using seed 1993, following~\cite{zhou2024EASE}.

\begin{table*}[t]
  \centering
  \caption{Comparison on 50-task benchmarks with B4 Inc4. Bold and underlined values indicate the best and second-best accuracy, respectively. Arrows indicate relative changes in Extra Params. and throughput from each host. Note that CARE for 50 tasks iterates multiple passes of the backbone to predict task identity during inference, leading to slower speeds.}
  {\small
  \setlength{\tabcolsep}{1mm}
  \begin{tabular}{l|cc|cc|cc|cc}
    \toprule
    \multirow{2}{*}{Method}
      & \multicolumn{2}{c|}{ImageNet-R}
      & \multicolumn{2}{c|}{ImageNet-A}
      & \multicolumn{2}{c|}{ObjectNet}
      & \multirow{2}{*}{\shortstack{Extra\\Params. (M)}}
      & \multirow{2}{*}{Images/s} \\
      & $\bar{A}$ & $A_T$
      & $\bar{A}$ & $A_T$
      & $\bar{A}$ & $A_T$
      & & \\
    \midrule
    L2P          & 57.86 & 48.33 & 49.89 & 36.41 & 57.76 & 45.13 & 0.2    & 321.6 \\
    DualPrompt   & 55.38 & 47.40 & 43.85 & 29.95 & 54.37 & 41.13 &    4.82 & 312.24 \\
    CODA-Prompt  & 55.82 & 45.43 & 38.24 & 26.60 & 50.39 & 39.38 &    3.99 & 305.93 \\
    InfLoRA & 67.56 & 59.42 & 40.19 & 28.70 & 63.32 & 54.37 &0.15 & 444.84\\
    SD-LoRA & 69.89 & 60.28 &  44.64 & 31.28 & 65.44 & 55.83 & 0.15 & 438.13 \\
    APER-Adapter & 69.29 & 61.12 & 61.29 & 48.58 & 69.07 & 56.23 &    1.50 & 311.19 \\
    EASE         & 76.51 & 68.67 & 59.86 & 47.53 & 68.65 & 54.45 & 67.2    & 11.1 \\
    SEMA         & 67.80 & 59.32 & 52.99 & 40.68 & 61.02 & 46.38 & 3.29    & 377.53 \\
    TUNA         & 80.93 & 75.48 & 67.82 & 58.72 & 72.56 & 58.37 & 15.8    & 11.6 \\
    MOS          & 75.22 & 67.18 & 63.72 & 51.22 & 63.70 & 49.02 & 15.5    & 11.2 \\
    \midrule
    CARE         & \textbf{82.92} & 76.98 & \underline{69.85} & \underline{59.91} & \textbf{76.88} & \underline{65.13} & 32.7 & 3.9 \\
    \rowcolor[rgb]{0.85,0.85,0.85}\textbf{CARE + S2LMem}
                 & 82.56 & \underline{77.01} & 69.53 & 59.85 & \underline{76.77} & \textbf{65.19} & 27.1 & 4.6 \\
    \rowcolor[rgb]{0.93,0.96,1.0}\textit{$\Delta$ vs. CARE}
                 & {\footnotesize $-0.36$} & {\footnotesize $+0.03$}
                 & {\footnotesize $-0.32$} & {\footnotesize $-0.06$}
                 & {\footnotesize $-0.11$} & {\footnotesize $+0.06$}
                 & {\footnotesize $\downarrow 17.1\%$} & {\footnotesize $\uparrow 17.9\%$} \\
    \midrule
    MiN          & 82.26 & 75.72 & 66.15 & 57.08 & 71.96 & 58.92 & 51.6 & 287.3 \\
    \rowcolor[rgb]{0.85,0.85,0.85}\textbf{MiN + S2LMem}
                 & \underline{82.65} & \textbf{78.10} & \textbf{70.82} & \textbf{60.29} & 76.37 & 63.15 & 46.2 & 343.3 \\
    \rowcolor[rgb]{0.93,0.96,1.0}\textit{$\Delta$ vs. MiN}
                 & {\footnotesize $+0.39$} & {\footnotesize $+2.38$}
                 & {\footnotesize $+4.67$} & {\footnotesize $+3.21$}
                 & {\footnotesize $+4.41$} & {\footnotesize $+4.23$}
                 & {\footnotesize $\downarrow 10.4\%$} & {\footnotesize $\uparrow 19.5\%$} \\
    \bottomrule
  \end{tabular}%
  }
  \label{tab:main_50}
\end{table*}

\subsection{Main Results}

\paragraph{Long task sequence performance and efficiency.}
Table~\ref{tab:main_long} evaluates the effectiveness of S2LMem for very long task sequences from 100 to 301 tasks, including the full S2LMem configuration with $|\Omega|=12$ and hybrid configurations that integrate S2LMem into existing adapter-expansion methods.
Remarkably on 301 tasks, pure S2LMem ($|\Omega|=12$) achieves 67.13\% final accuracy with 30.1M extra parameters and a throughput of 411.9 images per second.
Compared to the strongest baseline CARE, which stores an adapter for each task, S2LMem's final accuracy remains comparable (67.13 vs 68.51) while providing \textbf{$19\times$ the throughput of CARE}.
This efficiency comes from the fixed-size memory module, whereas adapter-expansion methods (TUNA, MOS, MiN, CARE) require a separate adapter for each task, so their cost grows with the number of tasks.

When integrated into existing methods, hybrid S2LMem configurations improve efficiency while closely matching CARE.
Across all four settings, CARE+S2LMem achieves competitive performance to CARE in both average incremental accuracy $\bar{A}$ and final accuracy $A_T$.
At 301 tasks, inclusion of S2LMem improves $A_T$ from 68.51\% to 68.63\% while using 24.4\% fewer extra parameters and providing 31\% higher throughput.
MiN+S2LMem consistently improves both accuracy metrics from 100 to 301 tasks.
Its advantage is largest at 301 tasks, where $\bar{A}$ increases by 3.86\% and $A_T$ by 4.92\%, together with 22.3\% fewer extra parameters and 26\% higher throughput.
Moreover, from 100 to 301 tasks, the absolute parameter saving grows from 20.5M to 131.2M for CARE and from 16.5M to 61.2M for MiN.
These trends show how replacing task-specific branches at layers in $\Omega$ yields increasing efficiency benefits over longer streams.

Overall, Table~\ref{tab:main_long} shows that one fixed-size memory bank can support a 301-task stream with final accuracy close to state-of-the-art, while hybrid memory configurations can preserve or improve the accuracy of their respective hosts.

\paragraph{Accuracy-efficiency tradeoffs across 50-task benchmarks.}
Table~\ref{tab:main_50} reports results on ImageNet-R, ImageNet-A, and ObjectNet, each divided into 50 tasks.
CARE+S2LMem uses 17.1\% fewer extra parameters and provides 17.9\% higher throughput while keeping $A_T$ within 0.06\% of CARE on all three benchmarks.
MiN+S2LMem improves both $\bar{A}$ and $A_T$ on every benchmark, with final-accuracy gains of 2.38\%, 3.21\%, and 4.23\% on ImageNet-R, ImageNet-A, and ObjectNet, respectively.
It also uses 10.4\% fewer extra parameters and provides 19.5\% higher throughput than MiN.

Together with Table~\ref{tab:main_long}, these results show that S2LMem's efficiency gains are already present at 50 tasks and increase as OmniBenchmark-1K extends from 100 to 301 tasks.
Across the evaluated datasets and schedules, CARE+S2LMem maintains final accuracy, while MiN+S2LMem consistently improves it.
Overall, integrating S2LMem into CARE and MiN improves their accuracy-efficiency tradeoff.

\subsection{Ablation Studies}

Unless stated otherwise, ablations use CARE+S2LMem on OmniBenchmark-1K under B10 Inc10 with 100 tasks and seed 1993, varying one factor at a time.

\paragraph{Accuracy-efficiency tradeoff.}
Table~\ref{tab:abl_layers} studies the effect of $|\Omega|$, the number of transformer layers where S2LMem replaces the host's task‑specific adapters, with the replaced layers distributed uniformly across depth.
All rows except the final one use CARE as the host, whereas the final row uses MiN's classifier, as in Table~\ref{tab:main_long} and is included only for reference.
At the highlighted default $\Omega=\{3,7,11\}$, CARE+S2LMem uses 21.9\% fewer extra parameters and provides 28\% higher throughput while matching CARE's accuracy.
Across the CARE-classifier sweep from $|\Omega|=0$ to $|\Omega|=12$, extra parameters decrease by 95.6\%, from 93.6M to 4.1M, and throughput increases by 653.7\%, from 64.2 to 483.9 images/s.
Over the same range, $\bar{A}$ and $A_T$ decrease by only 1.02\% and 1.92\%, respectively, and both remain close to CARE through $|\Omega|=4$.
These results show that $|\Omega|$ controls the tradeoff between dedicated task capacity and efficiency.

\begin{table}[t]
  \centering
  \caption{Effect of $|\Omega|$ on OmniBenchmark-1K with 100 tasks. Replaced layers are uniformly distributed across depth.}

  {\small
  \setlength{\tabcolsep}{0.8mm}
  \begin{tabular}{lc|cc|cc}
    \toprule
    Variant & \shortstack{Memory\\layers}
      & Params & Image/s & $\bar{A}$ & $A_T$  \\
    \midrule
    CARE & 0  & 93.6 & 64.2 & 78.54 & 68.27 \\
  CARE+S2LMem & 1   & 88.5 & 69.3 & \textbf{78.67} & \textbf{68.40}  \\
  CARE+S2LMem & 2   & 80.8 & 75.1 & 78.59 & 68.32  \\
  \rowcolor[rgb]{0.85,0.85,0.85}\textbf{CARE+S2LMem}
    & 3 & 73.1 & 82.1 & 78.49 & 68.36  \\
  CARE+S2LMem & 4   & 65.4 & 90.5 & 78.17 & 68.24  \\
  CARE+S2LMem & 6   & 50.1 & 113.4 & 77.94 & 67.70 \\
  CARE+S2LMem & 8   & 34.8 & 155.5 & 78.25 & 67.47 \\
  CARE+S2LMem & 10  & 19.4 & 234.9 & 78.03 & 67.08 \\
  S2LMem w CARE & 12  & \textbf{4.1} & \textbf{483.9} & 77.52 & 66.35 \\
  \midrule
  S2LMem & 12  & 30.1 & 411.9 & 77.91 & 66.75 \\

    \bottomrule
  \end{tabular}%
  }
  \label{tab:abl_layers}
\end{table}

\paragraph{SLC design.}
Table~\ref{tab:abl_write} isolates how SLC selects and updates important entries.
SLC raises final accuracy from
65.62\% with unrestricted updates to 68.36\% (+2.74), confirming the need to stabilize the shared bank.
Among variants selected by retrieval frequency, freezing the top-$m$ halfkeys and their retrieved values reaches 66.50 $A_T$, while interpolating (Eq. \ref{eq_memory_write}) them raises $A_T$ to 67.90, showing the benefit of retaining plasticity.
SLC further interpolates all values in the rows or columns of selected halfkeys, adding 0.46\% to reach the best $A_T$ of 68.36, which validates the protection of associated values.
When the complete SLC update process is maintained but the selection criterion is changed, magnitude‑based selection reduces $A_T$ by $0.52$ percentage points, while random selection causes a sharp drop of $3.26$ points, together confirming that retrieval frequency is a strong importance signal.
Finally, replacing SLC with an EWC‑based update~\cite{kirkpatrick2017EWC} lowers $A_T$ by $0.95$, further supporting the effectiveness of SLC.
In summary, retrieval‑frequency selection, soft interpolation, and row‑column value protection each contribute necessary gains.

\begin{table}[t]
  \centering
  \caption{Ablation of SLC design.
    }
  \label{tab:abl_write}
  {\small
  \setlength{\tabcolsep}{1mm}
  \begin{tabular}{lcc}
    \toprule
    Memory update strategy & $\bar{A}$ & $A_T$ \\
    \midrule
    Unrestricted & 76.04 & 65.62 \\
    Hard freeze (usage frequency) & 76.99 & 66.50 \\
    Interpolation (usage frequency, top‑$m$) & 77.99 & 67.90 \\
    \rowcolor[rgb]{0.85,0.85,0.85} \textbf{SLC} & 78.49 & 68.36 \\
    \midrule
    Magnitude-based top‑$m$ & 78.21 & 67.84 \\
    Random top‑$m$ & 76.89 & 65.10 \\
    \midrule
    EWC instead of SLC & 77.64 & 67.41 \\
    \bottomrule
  \end{tabular}
  }
\end{table}

\paragraph{Memory bank size and design.}
Table~\ref{tab:abl_bank} studies bank capacity, key factorization, and sharing across layers in $\Omega$.
Across the $32\times32$, $64\times64$, and $128\times128$ banks, $\bar{A}$ and $A_T$ vary by at most 0.19\% and 0.30\%, showing that S2LMem is robust to memory size and the default bank of 4096 values is sufficient.
With the same $64\times64$ value table, factorized halfkeys use 55.2\% fewer memory parameters than dense keys, improve $A_T$ by 1.01\%, and increase throughput by 15.8\%.
Using a separate bank at each of the layers in $\Omega$ raises $\bar{A}$ and $A_T$ by 0.11\% and 0.13\%, but triples the bank parameters while leaving throughput almost unchanged, so sharing provides a parameter‑efficient solution.
Finally, replacing S2LMem with a shared adapter decreases $A_T$ by 1.91, showing that the full memory design is essential.

\begin{table}[t]
  \centering
  \caption{Memory-bank design on 100-task OmniBenchmark-1K. Gray rows denote the default configuration.}
  {\small
  \setlength{\tabcolsep}{0.84mm}
  \begin{tabular}{llcc|cc}
    \toprule
    Design & Variant & \shortstack{Bank\\param (M)}
      & Images/s & ${\bar{A}}$ & ${A_T}$ \\
    \midrule
    Size & $32\times32$ values  & 1.30 & 82.6 & 78.37 & 68.10 \\
    \rowcolor[rgb]{0.85,0.85,0.85}
      & $64\times64$ values  & 2.51 & 82.1 & 78.49 & 68.36 \\
      & $128\times128$ values & 7.28 & 83.6 & 78.56 & 68.40 \\
    \midrule
    Keys & Dense keys & 5.60 & 70.9 & 77.02 & 67.35 \\
    \rowcolor[rgb]{0.85,0.85,0.85}
      & Factorized halfkeys & 2.51 & 82.1 & 78.49 & 68.36 \\
    \midrule
    Sharing & Separate banks & 7.53 & 82.0 & 78.60 & 68.49 \\
    \rowcolor[rgb]{0.85,0.85,0.85}
      & One shared bank & 2.51 & 82.1 & 78.49 & 68.36  \\
    \midrule
    Shared &  &  &  &  &  \\
    Adapter & No memory bank & 2.50 & 83.3 & 76.89 & 66.45 \\
    \bottomrule
  \end{tabular}%
  }
  \label{tab:abl_bank}
\end{table}

\paragraph{Memory read design.}
Table~\ref{tab:abl_read} ablates two aspects of the memory read: how the query and output projections are trained, and which tokens are used to query the bank.
Updating $W_q$ and $W_v$ on every task reduces $\bar{A}$ and $A_T$ by 0.37\% and 0.52\% compared to freezing them after task 1.
This confirms that fixing the query and output spaces provides a stable reference frame while the halfkeys and values adapt to new tasks.
For the query input, reading from every token delivers the highest accuracy ($A_T=68.36$), outperforming both the CLS‑only read (68.17) and the mean‑token read (67.77).
The mean‑token variant averages all token features before a single read, and the CLS‑only variant uses just the CLS token, both discarding the token‑level diversity that the default every‑token read exploits.

\begin{table}[h]
  \centering
  \caption{Ablation of the memory read design.}
  {\small
  \setlength{\tabcolsep}{1mm}
  \begin{tabular}{ll|cc}
    \toprule
    Design choice & Variant & $\mathbf{\bar{A}}$ & $\mathbf{A_T}$ \\
    \midrule
    Query/Value Projection & Trained on every task & 78.12 & 67.84 \\
    \rowcolor[rgb]{0.85,0.85,0.85}
      & Frozen after first task & 78.49 & 68.36 \\
    \midrule
    Query input & CLS token & 78.33 & 68.17 \\
      & Mean of all tokens & 77.92 & 67.77 \\
    \rowcolor[rgb]{0.85,0.85,0.85}
      & Every token & 78.49 & 68.36\\
    \bottomrule
  \end{tabular}%
  }
  \label{tab:abl_read}
\end{table}

\paragraph{Robustness and additional ablations.}
Table~\ref{tab:abl_robustness} compare the ImageNet-21K pretrained ViT-B/16 and its ImageNet-1K fine-tuned variant~\cite{dosovitskiy2020vit} over three seeds to shuffle class orders on OmniBenchmark-1K 301 tasks.
Results show that CARE+S2LMem consistently outperforms CARE in all four comparisons, while MiN+S2LMem improves $A_T$ by +4.98 and +3.52\%.
Adding S2LMem changes the task-order standard deviation by at most 0.06\% in $A_T$.

S2LMem is also robust to hyperparameter choices. Table~\ref{tab:abl_hyper} examines the sensitivity of S2LMem to its three main hyperparameters: the number of values retrieved per token $k$, the number of halfkeys selected after each task $m$, and the SLC interpolation coefficients in Eq.~\ref{eq_memory_write}.
Across $k\in\{8,16,32\}$, $A_T$ vary by at most 0.21\%.
Across $m\in\{1,2,4\}$, $A_T$ vary by at most 0.73\%, with $m=2$ performing best.
The default interpolation tuple $(0.25,0.50,0.90)$ for $(\alpha_{\text{old}},\alpha_{\text{value}},\alpha_{\text{new}})$ also performs best among the tested tuples.
Even the weakest tested stabilization, $(0.90,0.90,0.90)$, remains 1.23\% higher in $\bar{A}$ and 1.32\% higher in $A_T$ than unrestricted updates in Table 4.
Thus, S2LMem is not sensitive to hyperparameter choices, with small $\alpha_{\text{old}}$ and $\alpha_{\text{val}}$ being preferable.

\begin{table}[t]
  \centering
  \caption{Robustness to backbone and task ordering. Mean $\pm$ standard deviation over three seeds (1993, 1994, 1995) on the 301-task OmniBenchmark‑1K. Backbones: IN21K = ViT‑B/16‑IN21k, IN1K = ViT‑B/16‑IN1k.}
  {\small
  \setlength{\tabcolsep}{1mm}
 \begin{tabular}{ll|cc}
    \toprule
    \multirow{2}{*}{Variant} & \multirow{2}{*}{Method}
      & \multicolumn{2}{c}{301 Tasks} \\
      & & $\mathbf{\bar{A}}$ & $\mathbf{A_T}$ \\
    \midrule
     IN21K & CARE  & 76.94$\pm$0.44 & 68.35$\pm$0.16 \\
    \rowcolor[rgb]{0.85,0.85,0.85}
      & CARE+S2LMem & \textbf{77.13}$\pm$0.35 & \textbf{68.52}$\pm$0.20  \\
    & MiN  & 71.37$\pm$0.51 & 59.48$\pm$0.29 \\
    \rowcolor[rgb]{0.85,0.85,0.85}& MiN+S2LMem  & \textbf{75.08}$\pm$0.45 & \textbf{64.46}$\pm$0.32 \\
    \midrule
     IN1K & CARE  & 76.25$\pm$0.74 & 66.95$\pm$0.36 \\
    \rowcolor[rgb]{0.85,0.85,0.85}
      & CARE+S2LMem  & \textbf{76.28}$\pm$0.61 & \textbf{67.26}$\pm$0.32 \\
    & MiN  & 69.78$\pm$0.59 & 58.66$\pm$0.27 \\
   \rowcolor[rgb]{0.85,0.85,0.85} & MiN+S2LMem  &  \textbf{74.11}$\pm$0.57 & \textbf{62.18}$\pm$0.33 \\
    \bottomrule
  \end{tabular}%
  }
  \label{tab:abl_robustness}
\end{table}

\begin{table}[t]
  \centering
  \caption{Hyperparameter sensitivity for CARE+S2LMem on OmniBenchmark-1K (100 tasks).
    Default settings in gray.}
  \label{tab:abl_hyper}
  \small{
  \begin{tabular}{lccc}
    \toprule
    Hyperparameter & Setting & $\bar{A}$ & $A_T$ \\
    \midrule
    $k$ & 8 & 78.30 & 68.23 \\
    \rowcolor[rgb]{0.85,0.85,0.85}
    & 16 & 78.49 & 68.36 \\
    & 32 & 78.35 & 68.44 \\
    \midrule
    $m$
      & 1 & 77.99 & 67.63 \\
    \rowcolor[rgb]{0.85,0.85,0.85}
      & 2 & 78.49 & 68.36 \\
      & 4 & 78.05 & 68.04 \\
    \midrule
    $(\alpha_{\text{old}},\alpha_{\text{value}},\alpha_{\text{new}})$
      & (0.10, 0.25, 0.90) & 77.53 & 67.88 \\
    \rowcolor[rgb]{0.85,0.85,0.85}
      & (0.25, 0.50, 0.90) & 78.49 & 68.36 \\
      & (0.50, 0.75, 0.90) & 78.11 & 68.10 \\
      & (0.90, 0.90, 0.90) & 77.27 & 66.94 \\
    \bottomrule
  \end{tabular}
  }
\end{table}

\subsection{Analysis of Long-Sequence Behavior}
\label{sec:ham_long_sequence}
Our S2LMem is designed for long task sequence continual learning. A natural concern is that the capacity of S2LMem, which is the plastic region to learn new tasks will run out given large number of tasks. Nevertheless, our analysis shows that the memory bank in S2LMem is far from saturation even for 301 tasks on OmniBenchmark-1K.

Specifically, we examine whether the protected region $\mathcal{P}_T$ saturates on a long stream $T=301$ by analyzing the saved SLC statistics from the 301-task MiN+S2LMem run on OmniBenchmark-1K.
In this analysis we denote $r$ and $c$ as the numbers of protected row and column halfkeys in $\mathcal{P}_T$, respectively.
For the $64\times64$ value table, the numbers of associated and unrestricted values are $64r+64c-rc$ and $(64-r)(64-c)$, respectively.
Table~\ref{tab:ham_long_sequence} reports their evolution from 1 to 301 tasks.

\begin{table}[t]
  \centering
  \caption{SLC dynamics for MiN+S2LMem over 301 OmniBenchmark-1K tasks (seed 1993). Percentages are relative to the 4096-value table.}
  \label{tab:ham_long_sequence}
  \begingroup
  \setlength{\tabcolsep}{3.2pt}
  \resizebox{\columnwidth}{!}{%
  \begin{tabular}{rccrr}
    \toprule
    \shortstack{Tasks\\seen} & \shortstack{Protected\\rows} & \shortstack{Protected\\columns}
      & \shortstack{Associated\\values} & \shortstack{Unrestricted\\values} \\
    \midrule
      1 & 1/64 & 1/64 & 127 (3.10\%) & 3969 (96.90\%) \\
     51 & 4/64 & 7/64 & 676 (16.50\%) & 3420 (83.50\%) \\
    101 & 7/64 & 9/64 & 961 (23.46\%) & 3135 (76.54\%) \\
    151 & 7/64 & 9/64 & 961 (23.46\%) & 3135 (76.54\%) \\
    201 & 9/64 & 9/64 & 1071 (26.15\%) & 3025 (73.85\%) \\
    251 & 9/64 & 9/64 & 1071 (26.15\%) & 3025 (73.85\%) \\
    301 & 9/64 & 9/64 & 1071 (26.15\%) & 3025 (73.85\%) \\
    \bottomrule
  \end{tabular}
  }
  \endgroup
\end{table}

We note that selecting $m=2$ halfkeys after each task does not imply that two previously unseen halfkeys are added to the protected set $\mathcal{P}_T$. A selected halfkey is added only on its first occurrence.
Across tasks 2-301, 97.33\% of the selected halfkeys were already protected, and selection reuse was 100\% over the final 100 tasks.
Consequently, the protected set last grew after the 161st task and ended with only 9 of 64 halfkeys on each axis. Therefore, 73.85\% of the values remained unrestricted after all 301 tasks.
This indicates that many tasks re-use knowledge learned by historical tasks in the memory bank.
These measurements show that S2LMem does not saturate even after learning 301 tasks and 1000 classes on OmniBenchmark-1K, demonstrating potential to apply it to even longer task sequences.

\textbf{Remark.}
The high reuse rate of halfkeys in the protected set $\mathcal{P}_t$ does not imply that memory retrieval concentrates on the two selected halfkeys.
To examine how broadly retrievals are distributed, we normalize the retrieval counts over all 128 halfkeys for each task to obtain a probability distribution $p$.
We then compute $\exp(H)$, where $H=-\sum_{i=1}^{128}p_i\ln p_i$.
Intuitively, if retrievals are distributed uniformly over 100 halfkeys, this quantity equals 100.
Its average across tasks is 98.06, and the two most frequently retrieved halfkeys together account for only 6.58\% of retrievals on average.
These results suggest that retrievals remain broadly distributed even though the same halfkeys are repeatedly selected for protection.

\section{Limitations}
The constant-size claim applies to S2LMem's shared adaptation memory, not to the complete continual-learning model. The classifier depends on the number of classes.
The bank itself also has finite capacity. Longer streams, greater task heterogeneity, or stronger distribution shifts may saturate the bank faster. Moreover, designed for long task sequences, we observe that full S2LMem does not achieve strong performance when number of tasks is small. Finally, S2LMem is inspired by the short-term and long-term biological memory, but it is an engineering abstraction that captures a small subset of these principles. Biological learning involves mechanisms substantially more complex than the SLC.

\section{Conclusion}
We introduce S2LMem, a constant-size shared memory for efficient continual learning over long task sequences.
Product-key retrieval and stable long-term consolidation keep it competitive across hundreds of tasks. In hybrid configurations, the bank stores reusable knowledge while task-specific adapters provide specialization, improving efficiency while retaining competitive accuracy.
This paper also highlights an efficiency issue for long task sequences that prior CL works do not sufficiently consider.
Future work should extend S2LMem beyond classification and explicit task boundaries, and evaluate stronger distribution shifts, class imbalance, and multimodal data to improve the predictability of long-term accuracy and resource use.

\section*{Acknowledgements}
This work was supported by Hong Kong Research Grants Council under the NSFC/RGC Collaborative Research Scheme (Grant CRS HKU703/24).

\bibliography{aaai2027}

\input{appendix}

\end{document}

%% file: appendix.tex
\appendix
\numberwithin{equation}{section}
\numberwithin{table}{section}
\twocolumn[{\centering\LARGE\bfseries Appendix\par\medskip}]

\section{Theoretical Analysis of SLC}
\label{app:ham_analysis}

We characterize the quantities directly controlled by SLC. The analysis
shows that interpolation determines exactly how much of each protected update
is retained, retrieval frequency measures how often each halfkey participates
in memory reads, and interpolating associated values controls the task update
to the value at every address containing a protected halfkey.

\paragraph{Exact effect of interpolation.}
For any halfkey or value, let $\theta_{b,t}^{-}$ denote its pre-task state and
let $\theta_{b,t}^{+}=\theta_{b,t}^{-}+\Delta_{b,t}$ denote its state after
unrestricted task-$t$ training. SLC produces
\begin{align}
\widehat{\theta}_{b,t}
&=\theta_{b,t}^{-}+\alpha_{b,t}\Delta_{b,t},
\label{eq:app_ham_update}\\
\|\widehat{\theta}_{b,t}-\theta_{b,t}^{-}\|_2
&=\alpha_{b,t}\|\Delta_{b,t}\|_2.
\label{eq:app_ham_exact}
\end{align}
Here $\alpha_{b,t}$ is the coefficient assigned by
Eq.~\ref{eq_memory_write}, and equals $1$ for parameters that retain their
unrestricted update. The second equality shows that interpolation retains an
exact $\alpha_{b,t}$ fraction of the task update. In particular,
$\alpha_{\mathrm{old}}=0.25$ limits later changes to historical halfkeys,
$\alpha_{\mathrm{value}}=0.50$ limits later changes to values already
associated with them, and $\alpha_{\mathrm{new}}=0.90$ retains most of the
update for newly selected halfkeys and newly associated values. Since every
coefficient used by SLC is positive, protected memory remains trainable
while its changes are explicitly controlled.

This effect accumulates across tasks. If a parameter is protected from task
$s$ onward, then repeated application of Eq.~\ref{eq:app_ham_update} gives
\begin{equation}
\|\widehat{\theta}_{b,T}-\widehat{\theta}_{b,s}\|_2
\leq
\sum_{t=s+1}^{T}\alpha_{b,t}\|\Delta_{b,t}\|_2.
\label{eq:app_ham_cumulative}
\end{equation}
Thus, SLC replaces each unrestricted change to protected memory with a
known fraction of that change while continuing to incorporate later tasks.

\paragraph{What retrieval frequency measures.}
Let $\mathcal Z_t$ contain all token queries obtained by forwarding
$\mathcal D_t$ through the trained task-$t$ model across the layers in
$\Omega$. For each query $z\in\mathcal Z_t$, let $\mathcal I_k(z)$ be its
final retrieved address set. The row count used by SLC is
\begin{equation}
c_i^{\mathrm r}
=\sum_{z\in\mathcal Z_t}
\sum_{(p,q)\in\mathcal I_k(z)}\mathbf 1[p=i],
\label{eq:app_ham_count}
\end{equation}
with an analogous count $c_j^{\mathrm c}$ for each column halfkey. Because
each query retrieves exactly $k$ addresses,
$c_i^{\mathrm r}/(k|\mathcal Z_t|)$ is the empirical fraction of retrieved
addresses that contain row halfkey $i$.

This count has a direct connection to the memory read. At the same trained
state used to collect the counts, define the weighted value sum
\begin{equation}
\mathbf r(z)=
\sum_{(i,j)\in\mathcal I_k(z)}a_{ij}(z)\mathbf V_{ij}.
\label{eq:app_ham_weighted_value}
\end{equation}
This is the part of Eq.~\ref{eq_memory_read} directly controlled by
interpolation of the halfkeys and values. The output projection $W_v$ and
scaling parameter $\gamma$ are not part of the SLC update.
Accordingly, the bounds below isolate the changes that SLC directly
controls.
Consider a local halfkey change for which the selected row halfkeys, selected
column halfkeys, and final retrieved addresses remain unchanged. If
$\|\mathbf V_{ij}\|_2\leq M$ and
$\|\mathbf q^{\mathrm r}(z)\|_2\leq Q_{\mathrm r}$, then
\begin{align}
\frac{\partial\mathbf r(z)}{\partial\mathbf K_i^{\mathrm r}}
&=\sum_{j:(i,j)\in\mathcal I_k(z)}a_{ij}(z) \nonumber\\
&\quad{}\times
\bigl(\mathbf V_{ij}-\mathbf r(z)\bigr)
\bigl(\mathbf q^{\mathrm r}(z)\bigr)^{\top}.
\label{eq:app_ham_jacobian}
\end{align}
Since the normalized weights are nonnegative and sum to one,
$\|\mathbf r(z)\|_2\leq M$. Averaging the norm of this derivative over the
task data therefore gives
\begin{align}
&\frac{1}{|\mathcal Z_t|}\sum_{z\in\mathcal Z_t}
\left\|\frac{\partial\mathbf r(z)}
{\partial\mathbf K_i^{\mathrm r}}\right\|_{\mathrm F}
\nonumber\\
&\qquad\leq
2M Q_{\mathrm r}\frac{c_i^{\mathrm r}}{|\mathcal Z_t|}.
\label{eq:app_ham_jacobian_bound}
\end{align}
Retrieval frequency therefore measures how often a halfkey participates in
the memory read and appears directly in an upper bound on its average local
effect. Once a halfkey selected after task $t$ enters $\mathcal P_t$, its
identity remains in the accumulated protected set after $\mathcal D_t$ is no
longer available. SLC thus retains a data-dependent record of halfkeys
selected by retrieval frequency without storing historical examples or using
an external corpus.

\paragraph{How halfkeys and associated values affect the memory read.}
Fix a query and suppose its selected row halfkeys, selected column halfkeys,
and final retrieved addresses remain unchanged. Let
$(a^{-},\mathbf V^{-})$ and
$(\widehat a,\widehat{\mathbf V})$ denote the pre-task states and the states
after SLC, respectively. Define $\mathbf r^{-}$ and
$\widehat{\mathbf r}$ using Eq.~\ref{eq:app_ham_weighted_value}, and assume
$\|\mathbf V_{ij}^{-}\|_2\leq M$. If
\begin{equation}
\epsilon(z)=
\max_{(i,j)\in\mathcal I_k(z)}
|\widehat s_{ij}(z)-s_{ij}^{-}(z)|,
\label{eq:app_ham_epsilon}
\end{equation}
then the normalized weights satisfy
$\|\widehat a(z)-a^{-}(z)\|_1\leq2\epsilon(z)$, which gives
\begin{align}
\|\widehat{\mathbf r}(z)-\mathbf r^{-}(z)\|_2
&\leq
\sum_{(i,j)\in\mathcal I_k(z)}\widehat a_{ij}(z)
\|\widehat{\mathbf V}_{ij}-\mathbf V_{ij}^{-}\|_2
\nonumber\\
&\quad+2M\epsilon(z).
\label{eq:app_ham_read_change}
\end{align}
For the same fixed query, the change in an address score satisfies
\begin{align}
|\widehat s_{ij}(z)-s_{ij}^{-}(z)|
&\leq
\|\mathbf q^{\mathrm r}(z)\|_2
\|\widehat{\mathbf K}_i^{\mathrm r}
-\mathbf K_i^{\mathrm r,-}\|_2 \nonumber\\
&\quad+
\|\mathbf q^{\mathrm c}(z)\|_2
\|\widehat{\mathbf K}_j^{\mathrm c}
-\mathbf K_j^{\mathrm c,-}\|_2.
\label{eq:app_ham_score_change}
\end{align}
Equations~\ref{eq:app_ham_exact}, \ref{eq:app_ham_read_change}, and
\ref{eq:app_ham_score_change} show how the two parts of SLC complement
one another. Interpolation scales a protected halfkey's contribution to an
address-score change by its assigned coefficient and similarly scales the task
update to an associated value. Halfkeys outside $\mathcal P_t$ and values
outside its associated rows or columns retain their full task updates and
remain available to learn the new task.

The product-key structure explains why SLC includes all associated
values. A row halfkey can combine with every column halfkey and can therefore
participate in any address in its row. Similarly, a column halfkey can
participate in any address in its column. Updating only values observed during
the counting pass would leave other values addressable through the same
halfkey with their unrestricted updates. By interpolating every associated row
or column, SLC applies the exact control in
Eq.~\ref{eq:app_ham_exact} to every value address containing a protected
halfkey.

The three selected sets remain unchanged whenever, at each of the row, column,
and final address selections, the score difference between the last selected
and first unselected entry exceeds twice the largest absolute score change
among the entries compared at that stage. In the fixed-query setting above,
the analysis formally connects all three SLC design choices to the
memory read. Interpolation explicitly controls later updates, retrieval
frequency prioritizes repeatedly used halfkeys, and associated-value
interpolation follows the row and column structure of the memory bank. The
ablations in
Table~\ref{tab:abl_write} complement this local analysis by measuring their
effect in the complete continual learning model.

\section{Dataset Details}
\label{app:datasets}

\paragraph{ImageNet-R.}
ImageNet-R~\cite{hendrycks2021ImagenetR} contains renditions of objects from
200 ImageNet classes, including paintings, cartoons, sculptures, and other
non-photographic depictions. It evaluates robustness to changes in visual style
while preserving the object categories. We use all 200 classes and divide them
into 50 class-incremental tasks with four new classes per task.

\paragraph{ImageNet-A.}
ImageNet-A~\cite{hendrycks2021ImagenetA} contains naturally occurring images
from 200 ImageNet classes that are difficult for standard ImageNet classifiers.
It provides a challenging distribution shift involving unusual viewpoints,
contexts, and object appearances. We use all 200 classes in 50 tasks with four
new classes per task.

\paragraph{ObjectNet.}
ObjectNet~\cite{barbu2019objectnet} consists of real-world object images
collected under controlled variations in viewpoint, rotation, and background,
and is designed to test generalization beyond ImageNet-like image statistics.
Following the adopted continual-learning protocol, we use its 200-class split
and form 50 tasks with four new classes per task.

\paragraph{OmniBenchmark-1K.}
OmniBenchmark-1K~\cite{lou2026CARE} is a 1,000-class benchmark spanning a broad
range of visual concepts and is used to evaluate long class-incremental
sequences. We consider four stream lengths: 100 tasks with 10 classes per task;
151 tasks with 100 classes in the first task and six thereafter; 200 tasks with
five classes per task; and 301 tasks with 100 classes in the first task and
three thereafter.

For every benchmark, tasks have disjoint class sets, the class order is
shuffled according to the experiment seed, and evaluation after task $t$ covers
all classes observed through task $t$.

\section{Implementation Details}
\label{app:implementation}

We provide the architecture, optimization, and evaluation settings needed to
reproduce S2LMem. Unless stated otherwise, S2LMem introduces no new loss term and is
optimized through the loss of the host method. All experiments are exemplar
free and use a ViT-B/16 initialized from ImageNet-21K pretraining. Images are
processed at $224\times224$ resolution. Training uses a random resized crop and
horizontal flipping, whereas evaluation resizes the shorter side to 256 pixels
and takes a $224\times224$ center crop. We retain the dataset-specific color
jitter and normalization of each host implementation.

\subsection*{Host integration and parameter sharing}
Let $\Omega$ denote the transformer blocks equipped with S2LMem. At every
$\ell\in\Omega$, we remove the complete task-specific residual adaptation
branch and any selection, gating, or aggregation used only by that branch. The
S2LMem residual is inserted at the same location, while the backbone computation
within the block is unchanged. Blocks outside $\Omega$ retain the host's
original task-specific branches and inference procedure.

All tasks and all blocks in $\Omega$ use one parameter instance
\[
\Phi=\{W_q,W_v,\mathbf{K}^{\mathrm r},\mathbf{K}^{\mathrm c},
\mathbf{V},\gamma\}.
\]
Here $W_q$ and $W_v$ denote the complete affine query and output projections,
including their biases. They are distinct projections, but are shared with the
rest of the bank across tasks and S2LMem blocks. Sharing $\Phi$ across tasks makes
the adaptation-memory size independent of $T$. Sharing it across blocks gives
an additional fixed reduction, but is not required for across-task scaling.

In the default hybrid configuration, $\Omega=\{3,7,11\}$, using zero-based
block indices. S2LMem replaces CARE's parallel FFN-adaptation branch at these
blocks and MiN's post-block task-specific branch at the corresponding blocks.
The remaining nine blocks follow the unmodified host implementation. The
all-memory configuration sets $\Omega=\{0,\ldots,11\}$.

\subsection*{Memory dimensions and sparse retrieval}
We use one retrieval head. The key/query dimension and value dimension are
$d_k=768$ and $d_v=384$, respectively. The bank contains $n=64$ row halfkeys
and $n=64$ column halfkeys, each in $\mathbb{R}^{d_k/2}$, and an
$n\times n$ value table with entries in $\mathbb{R}^{d_v}$. Hence, the bank has
$N=n^2=4096$ value addresses.

The reported runs use $k=16$ in both retrieval stages. For each token, the
top-$k$ row scores and top-$k$ column scores define $k^2=256$ product-key
candidates. We sum the corresponding halfkey scores, retain the top $k=16$
combined candidates, apply a softmax over these scores in FP32, and aggregate
exactly 16 values. The weighted value is mapped to the transformer hidden
dimension by $W_v$, scaled by $\gamma$, and added at the residual location
inherited from the removed branch. Query aggregation is token-wise and no
memory dropout is used in the reported configuration.